# REDUCING ANNOTATION REQUIREMENTS IN PCB DEFECT DETECTION THROUGH SEMI-SUPERVISED LEARNING

***Assoc. Prof. Dr. Serkan SAVAŞ***

*Kırıkkale University, Faculty of Engineering and Natural Sciences, Department of Computer Engineering, Kırıkkale, Türkiye.*

*0000-0003-3440-6271*

***Assist. Prof. Dr. Mehmet MİLLİ***

*Bolu Abant İzzet Baysal University, Faculty of Engineering, Department of Computer Engineering, Bolu, Türkiye.*

*0000-0002-0759-4433*

## ABSTRACT

Accurate printed circuit board (PCB) defect detection is essential for automated manufacturing inspection, yet the development of fully supervised detectors requires substantial amounts of manually annotated images. This study investigates semi-supervised PCB defect detection under restricted annotation budgets by adapting the Soft Teacher teacher–student paradigm to a YOLOv8n object detector. Experiments were conducted on the DeepPCB dataset containing six defect categories. The training data were reorganized into 10% and 20% labeled scenarios, with the remaining images treated as unlabeled data, while fixed validation and held-out test sets were used for model selection and final evaluation. A class-aware pseudo-label filtering strategy was introduced based on preliminary analysis of teacher prediction quality across defect categories. The proposed semi-supervised models achieved mAP@0.5 values of 0.7887 and 0.8702 under the 10% and 20% labeled settings, respectively, with corresponding mAP@0.5:0.95 values of 0.5293 and 0.6257. Increasing the labeled proportion from 10% to 20% improved detection performance for all six defect categories, although the magnitude of improvement varied substantially across classes. Short circuit remained the most difficult defect to detect in both labeling scenarios, while considerably better results were obtained for spurious copper and pin-hole. Despite the contribution of the unlabeled images, neither semi-supervised model reached the performance of its supervised counterpart. This suggests that pseudo-labeled data can support training when annotations are scarce but cannot fully substitute for reliable manual annotations. We also tested CLIP as an additional mechanism for verifying the pseudo-labels generated by the teacher. This experiment did not improve the detection results, suggesting that a generic vision-language model may not be sufficiently sensitive to the subtle visual differences among PCB defect types. Taken together, the results show that semi-supervised training is a viable option for PCB defect detection when only a limited portion of the training data can be annotated. At the same time, the differences observed across defect categories show why overall detection scores alone are not sufficient for evaluating performance under limited supervision.

## INTRODUCTION

Printed circuit boards (PCBs) are used in almost every modern electronic system, making reliable PCB production an important part of electronics manufacturing. Surface defects introduced during production can affect both the functionality and reliability of the final product. Their impact is not limited to technical failures. Defective boards may also lead to additional costs associated with scrap, rework, interrupted production, and corrective procedures. Evidence from industrial PCB assembly shows that even relatively low defect rates can have noticeable economic consequences (Miedema et al., 2024). Detecting such defects at an early stage is therefore an important part of manufacturing inspection. Conventional inspection methods based on handcrafted image features or traditional machine-learning techniques, however, may struggle when defects differ in size, shape, or appearance. Deep-learning-based object detection has become a practical alternative for this task, offering improved detection accuracy together with efficient automated inspection (Chen et al., 2023).

Recent studies demonstrate that modern fully supervised detectors can achieve remarkably high performance on public PCB benchmarks. Bhattacharya and Cloutier (2022) presented a deep-learning framework incorporating transformer-based representations and reported competitive defect recognition performance. Xiao et al. (2024) proposed CDI-YOLO, an improved lightweight YOLO-based detector, achieving an mAP@0.5 of 98.3% while maintaining high inference speed. More recently, Chen et al. (2025) introduced MS-YOLO to improve the detection of small PCB defects through multiscale feature processing and edge enhancement, reporting an mAP@0.5 of 98.9%. Beyond CNN-based YOLO architectures, transformer-oriented approaches have also attracted increasing attention. Niaz et al. (2025) combined Vision Transformer representations with Mamba-based attention for high-precision PCB defect detection, while Li and Shanle (2026) developed a lightweight RT-DETR-derived architecture and reported an mAP@0.5 of 97.10%. Collectively, these studies indicate that PCB defect detection under fully supervised conditions has reached a relatively mature level, with recent methods frequently reporting mAP@0.5 values above 95% on established benchmarks.

Despite these advances, the high performance of fully supervised detectors is strongly dependent on the availability of sufficiently large and accurately annotated datasets. Creating object-detection annotations requires not only assigning defect categories but also precisely localizing individual defects, which can make the annotation process labor-intensive and time-consuming. This problem is particularly relevant in industrial PCB inspection, where defects may be small, visually similar, or unevenly distributed across categories (Chen et al., 2023; Zuo et al., 2026). Moreover, mature manufacturing processes naturally produce fewer defective samples, while changes in PCB layouts may limit the transferability of previously annotated data. These factors can result in scarce and class-imbalanced datasets and may cause conventional fully supervised models to overfit when only a small number of labeled examples are available (Lee et al., 2025; Niaz et al., 2025). Thus, although increasing model capacity and architectural complexity continues to improve detection performance, reducing dependence on costly manual annotation remains an important practical challenge for PCB inspection systems.

Reducing the need for manual annotation has been addressed through several learning strategies, including multitask learning, few-shot adaptation, semi-automatic labeling, data augmentation, and semi-supervised learning. Tsang et al. (2023), for instance, studied multitask learning for PCB soldering defect inspection and reported improvements under limited-data conditions. A different direction was taken by Lee (2025), who examined few-shot adaptation of foundation vision models for PCB inspection when only a small number of labeled samples were available. Lee et al. (2025) focused instead on reducing the annotation effort itself, using deep embeddings and density-aware clustering within a semi-automatic labeling framework. These studies approach the annotation problem from different perspectives. However, large collections of PCB images may still remain unused simply because they lack manual annotations. This makes learning from unlabeled images particularly relevant for industrial inspection, where collecting images is generally easier than producing detailed bounding-box annotations for them.

Semi-supervised object detection (SSOD) offers one way to make use of images for which manual annotations are unavailable. Instead of training only on a small labeled subset, SSOD combines these labeled samples with a larger collection of unlabeled images. Teacher–student models are commonly used for this purpose. The teacher predicts objects in the unlabeled images, and sufficiently reliable predictions are passed to the student as pseudo-labels. Techniques such as confidence filtering, consistency regularization, and weak and strong augmentations are typically used to limit the effect of unreliable predictions. Semi-supervised learning has already been explored in PCB inspection. Pham et al. (2023) used different augmentations of labeled and unlabeled images in a consistency-based framework and reported greater robustness to label noise than the corresponding fully supervised approach. Wang et al. (2025) followed a pseudo-labeling strategy with an enhanced YOLOv5 detector. Their semi-supervised configuration reached an mAP@0.5 of 94.3%, showing that unlabeled PCB images can provide useful training information when incorporated through pseudo-labels.

The usefulness of this additional information, however, depends heavily on the quality of the pseudo-labels. A teacher that produces incorrect predictions can transfer these errors to the student, while overly strict confidence filtering may discard detections that could otherwise contribute to training. This problem is especially relevant to PCB inspection because the six defect categories do not necessarily present the same level of visual difficulty. Previous studies have reported class-dependent differences, particularly for small or morphologically difficult defects such as spur and mouse bite (Zuo et al., 2026). Such differences may remain even with more advanced detection architectures or label-efficient training strategies. An overall mAP value can therefore provide an incomplete picture of semi-supervised performance. Examining individual defect classes is also necessary to determine where pseudo-label-based training performs reliably and where limited supervision continues to cause difficulty.

Although label-efficient PCB inspection has received increasing attention, some aspects remain less explored. Existing semi-supervised PCB studies have mainly used self-training, consistency-based learning, or relatively direct pseudo-labeling schemes. More advanced teacher–student SSOD approaches have received less attention in this application area. There is also limited evidence on how individual PCB defect classes behave when the annotation budget is explicitly restricted to a small fraction of the available training data. Many studies primarily report aggregate detection metrics, making it difficult to determine whether a reduction in labeled data affects all defect categories in a similar way. This class-level behavior is practically important: a model may retain a reasonable overall detection score while losing substantially more performance for particular defect types.

Motivated by these considerations, this study investigates label-efficient PCB defect detection using a Soft Teacher-based semi-supervised object detection framework with YOLOv8 as the underlying detector. Rather than proposing another increasingly complex detection architecture, the study focuses on the practical question of how semi-supervised detection behaves when the available annotation budget is deliberately restricted. Experiments are conducted under 10% and 20% labeled-data regimes, with the remaining training images treated as unlabeled data and exploited through teacher-generated pseudo-labels. Fully supervised models trained under corresponding label budgets are used as reference points, together with a fully supervised model trained using the complete labeled training set. In addition to aggregate detection metrics, class-wise performance is examined to determine whether the effects of limited supervision and pseudo-label learning are distributed uniformly across PCB defect categories.

This study focuses on the behavior of semi-supervised PCB defect detection when only a limited portion of the training data is annotated. We evaluate a Soft Teacher-based teacher–student model under two annotation budgets, using 10% and 20% of the training images as labeled data. The resulting models are compared with YOLOv8 baselines trained with the same labeled subsets, as well as with a fully supervised model trained on the complete training set. In addition to overall detection metrics, we examine AP@0.5 separately for each defect category to determine which classes are most affected by limited supervision. The study therefore provides an annotation-budget and class-level perspective on semi-supervised PCB inspection, allowing its benefits and limitations to be assessed beyond aggregate detection performance.

## MATERIALS AND METHODS

### Dataset and Experimental Data Preparation

We used the publicly available DeepPCB dataset introduced by Tang et al. (2019) for all experiments. The dataset consists of 1,500 PCB image pairs. Each pair includes a defect-free template and an aligned test image containing surface defects. The original images were captured with a linear-scan charge-coupled device (CCD), with a spatial resolution of approximately 48 pixels per millimeter. The original high-resolution PCB images, with dimensions of approximately (16,000 x 16,000) pixels, were subsequently cropped into (640 x 640)-pixel sub-images, aligned using template-matching techniques, and binarized to reduce illumination-related variations (Tang et al., 2019).

DeepPCB provides axis-aligned bounding boxes for six PCB defect categories: open circuit (open), short circuit (short), mousebite, spur, pin-hole, and spurious copper (copper). Each tested image contains approximately 3–12 defects. In the original release, Tang et al. (2019) used 1,000 image pairs for training and 500 for testing. We did not retain this original split because a separate validation set and controlled annotation-budget experiments were required. Only the defective test images and their bounding-box annotations were used in our experiments; the corresponding defect-free template images were excluded from the detector inputs.

For our experimental setup, the 1,500 defective images were repartitioned into three mutually exclusive subsets. Of these, 1,050 images formed the training pool, 300 were assigned to validation, and the remaining 150 were held out for testing. The partitioning procedure used a fixed random seed of 42. Once created, the validation and test sets remained fixed throughout the experiments, so every model was evaluated using the same images regardless of the amount of labeled training data available.

We then derived two limited-label settings from the 1,050 training images. The 10% setting contained 105 labeled and 945 unlabeled images, while the 20% setting contained 210 labeled and 840 unlabeled images. For semi-supervised training, annotations belonging to images designated as unlabeled were hidden from the learning algorithm. We also trained a fully supervised reference model using annotations from all 1,050 training images. This provided a reference point for the performance obtained when the entire training annotation budget was available.

Accordingly, the experimental design enabled the effect of annotation availability to be examined while maintaining identical validation and test conditions. The 10% and 20% settings were used for both supervised and semi-supervised experiments, whereas the complete training set provided the fully supervised reference condition. Table 1 summarizes the resulting experimental data configuration.

**Table 1.** Experimental dataset configuration under different annotation budgets.

| Setting | Labeled training images | Unlabeled training images | Validation images | Test images |
| --- | --- | --- | --- | --- |
| 10% labeled | 105 | 945 | 300 | 150 |
| 20% labeled | 210 | 840 | 300 | 150 |
| 100% labeled | 1,050 | – | 300 | 150 |

Representative examples of the six defect categories used in the experiments are presented in Figure 1.

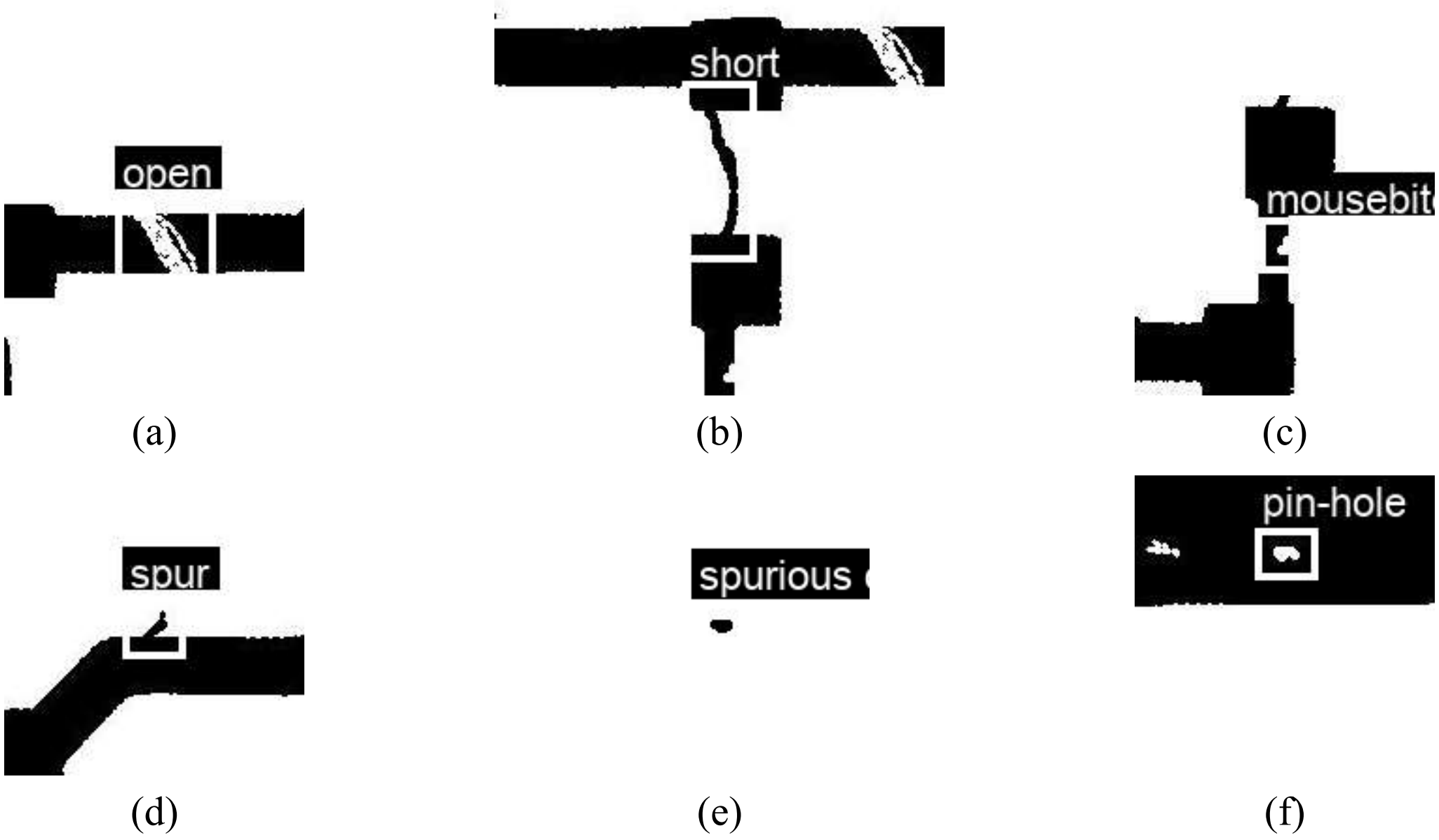

**Figure 1. Representative examples of the six PCB defect categories in the DeepPCB dataset: (a) open, (b) short, (c) mousebite, (d) spur, (e) spurious copper, and (f) pin-hole. Bounding boxes indicate the annotated defect regions.**

## Baseline Object Detector

YOLOv8n was used as the baseline detector in all experiments. Its relatively small model size and computational requirements made it suitable for repeated training under multiple annotation budgets, while retaining adequate capacity for PCB defect detection. YOLOv8, released by Ultralytics in 2023, uses an anchor-free detection head and incorporates updated backbone and neck components for feature extraction and object localization (Jocher et al., 2023). We selected the nano configuration to limit computational cost across the experimental runs.

Training started from pretrained YOLOv8n weights, with the detector configured for the six DeepPCB classes: open, short, mousebite, spur, spurious copper, and pin-hole. All images were resized to 640 × 640 pixels before being passed to the network, and the same input resolution was maintained across the experiments.

Three supervised models were trained to examine performance at different annotation levels. SUP-10 used 105 labeled images, corresponding to 10% of the training pool, and SUP-20 used 210 images (20%). SUP-100 was trained on all 1,050 annotated training images and represented the full-supervision setting. The same validation and held-out test sets were used for all three models, allowing their results to be compared without changes in the evaluation data.

SUP-10 and SUP-20 also provided matched baselines for the semi-supervised experiments. Each could be compared directly with a semi-supervised model given exactly the same number of manually annotated images but additional access to the remaining unlabeled portion of the training pool. SUP-100, in contrast, provided a reference for performance when annotations were available for the complete training set. This experimental design allowed the effect of incorporating unlabeled data to be examined separately from the effect of simply increasing the number of manual annotations.

## Semi-Supervised Soft Teacher Framework

To exploit the unlabeled portion of the PCB training data, a teacher–student semi-supervised object detection framework was developed based on the Soft Teacher paradigm proposed by Xu et al. (2021). Soft Teacher was originally introduced as an end-to-end semi-supervised object detection approach in which pseudo-labels for unlabeled images are generated online by a teacher detector, while a student detector is optimized jointly using labeled data and teacher-generated supervision. The teacher parameters are progressively updated from the student using an exponential moving average (EMA), allowing the quality of the teacher predictions to evolve during training rather than relying on pseudo-labels generated once by a fixed detector (Xu et al., 2021).

In the present study, this teacher–student principle was adapted to the YOLOv8n detector described in Section 2.2. The student and teacher networks shared the same YOLOv8n architecture and six-class output configuration. At the beginning of semi-supervised training, the student was initialized from pretrained YOLOv8n weights, while the teacher was initialized from the student parameters. Labeled and unlabeled images were handled differently during training. For labeled images, the student learned directly from the available bounding boxes and class annotations using the standard object detection loss. Unlabeled images were first weakly augmented and passed through the teacher to obtain candidate detections. These predictions were filtered using non-maximum suppression and confidence thresholds. The detections that remained after filtering were then used as pseudo-labels for a strongly augmented version of the same image, which was provided to the student for training.

The training objective included losses from both data streams. We denote the detection loss calculated from the ground-truth annotations of labeled images as $L_{\text{sup}}$, and the loss calculated from the accepted teacher pseudo-labels as $L_{\text{unsup}}$. The total student loss was defined as Equation (1).

$$L_{\text{total}} = L_{\text{sup}} + \lambda_u L_{\text{unsup}}$$

(1)

where ($\lambda_u$) controls the contribution of unlabeled samples to the optimization process. In the experiments, $\lambda_u$) was set to 1.0, assigning equal nominal weighting to the supervised and pseudo-labeled detection objectives. This formulation enables the student detector to learn simultaneously from reliable human annotations and additional training instances extracted from the unlabeled image pool.

Following each student update, the teacher parameters were updated through EMA rather than direct gradient-based optimization. For student parameters ($\theta_S$), teacher parameters ($\theta_T$), and EMA decay coefficient ($\alpha$), the update can be expressed as Equation (2).

$$\theta_T \leftarrow \alpha\theta_T + (1 - \alpha)\theta_S$$
(2)

The teacher was updated using an EMA decay of 0.999. This gradual update helps stabilize the teacher predictions by limiting the influence of short-term changes in the student parameters. It follows the general Soft Teacher principle in which an EMA-updated teacher continuously provides supervision for unlabeled samples during training (Xu et al., 2021).

Unlabeled images were not introduced from the beginning of training. We first used a warm-up period based on the labeled subset, giving the detector time to learn an initial representation of the PCB defect classes. Once this stage was completed, teacher detections that met the pseudo-label selection criteria were included in student training. Preliminary analysis showed that prediction reliability differed considerably among the six defect categories. We therefore used class-specific confidence thresholds rather than applying the same threshold to every class. The threshold selection procedure is described in Section 2.4.

After the warm-up stage, student and teacher updates continued iteratively. The student was optimized using both ground-truth annotations and accepted pseudo-labels, while its parameters were progressively incorporated into the teacher through EMA. The updated teacher then generated pseudo-labels for subsequent unlabeled samples. Figure 2 summarizes this semi-supervised training procedure.

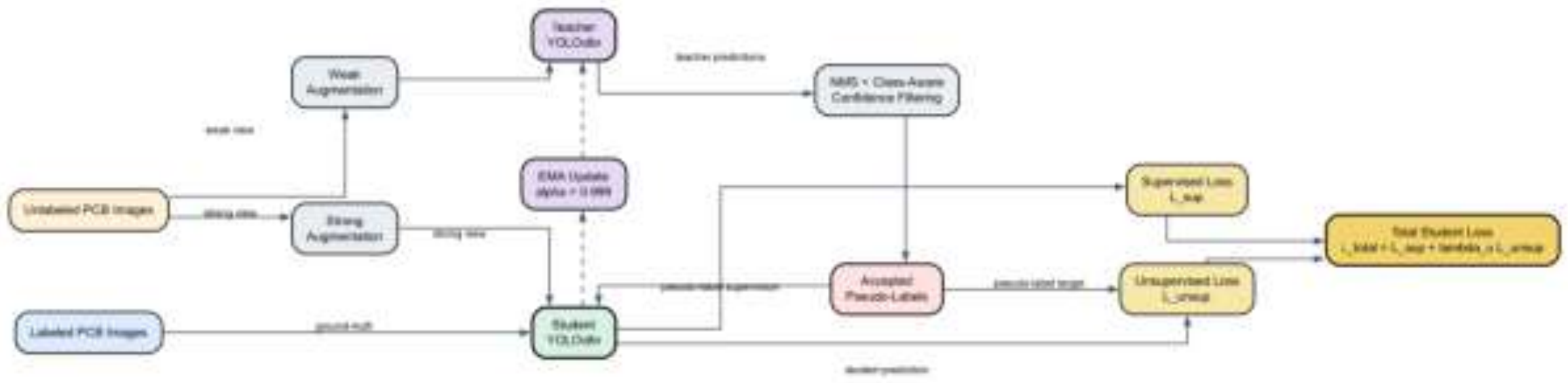

**Figure 2.** Overview of the proposed Soft Teacher-based semi-supervised PCB defect detection framework. The teacher generates pseudo-labels from weakly augmented unlabeled images, which are filtered using NMS and class-aware confidence thresholds. The student is trained using ground-truth annotations from labeled images together with strongly augmented unlabeled images and the accepted pseudo-labels. The teacher parameters are updated from the student through exponential moving average (EMA).

## Class-Aware Pseudo-Label Selection

The reliability of teacher-generated pseudo-labels is a critical factor in semi-supervised object detection because incorrect pseudo-labels may propagate prediction errors to the student model. A common strategy is therefore to retain only teacher detections whose confidence scores exceed a predefined threshold. However, applying a single global threshold assumes that prediction confidence is similarly calibrated across all defect categories, which may not hold for PCB defects with different visual characteristics.

An exploratory pseudo-label quality analysis was performed on the training pool to characterize class-dependent confidence behavior. For this diagnostic analysis only, the available ground-truth annotations were used to quantify the precision–recall trade-off of teacher predictions at different confidence thresholds; these annotations were not provided to the training algorithm. We examined teacher detections at several confidence levels and calculated precision, recall, and F1-score separately for each defect class. The relationship between confidence and pseudo-label quality was not the same across the six categories. For some defects, a higher threshold was needed to remove unreliable predictions. For others, lowering the threshold retained more potentially useful detections without an unacceptable loss in prediction quality.

This analysis was used to set the confidence threshold for each class. We used 0.80 for open, 0.60 for short, 0.50 for mousebite, 0.40 for spur, 0.60 for spurious copper, and 0.50 for pin-hole (Table 2). Before applying these thresholds, the teacher detections were processed with non-maximum suppression (NMS). A remaining detection was accepted as a pseudo-label only if its confidence score met the threshold specified for its predicted class.

**Table 2.** Class-specific confidence thresholds used for pseudo-label selection.

| Defect class | Confidence threshold |
| --- | --- |
| Open | 0.80 |
| Short | 0.60 |
| Mousebite | 0.50 |
| Spur | 0.40 |
| Spurious copper | 0.60 |
| Pin-hole | 0.50 |

The same class-specific thresholds were applied throughout the semi-supervised experiments. Rather than adding a separate detection component, this filtering step controlled which teacher predictions were used for student training. The threshold for spur was set lower because teacher predictions for this class showed low recall, allowing more candidate detections to remain available as pseudo-labels. Open was handled more conservatively with a higher threshold, reflecting the different confidence–quality behavior observed for this class. This class-aware filtering step is shown in Figure 2.

## Experimental Protocol and Evaluation Metrics

All experiments were conducted using the YOLOv8n architecture with an input resolution of $640 \times 640$ pixels. The models were initialized from pretrained YOLOv8n weights and trained for a maximum of 100 epochs. For the fully supervised experiments, a batch size of 16 was used, whereas the semi-supervised Soft Teacher experiments employed a batch size of 4 because both student and teacher networks, together with the weak and strong unlabeled views, were maintained during training. A fixed random seed of 42 was used throughout the experiments to improve reproducibility. The same detector architecture, validation set, and independent test set were maintained across the supervised and semi-supervised configurations.

The supervised experiments consisted of SUP-10, SUP-20, and SUP-100, corresponding to models trained using 10%, 20%, and 100% of the labeled training pool, respectively. The semi-supervised experiments, denoted ST-10 and ST-20, used the same labeled subsets as SUP-10 and SUP-20 while additionally exploiting the remaining training images as unlabeled data through the teacher–student framework described in Sections 2.3 and 2.4. Model selection was performed according to performance on the fixed validation set. The held-out test set containing 150 images was reserved exclusively for final performance evaluation and was not used for model training or model selection.

The experiments were performed on a MacBook Pro equipped with an Apple M2 Pro system-on-chip, comprising a 10-core CPU (6 performance and 4 efficiency cores), a 16-core integrated GPU, and 16 GB of unified memory. The system operated under macOS 26.6.2, and GPU-accelerated training was performed through Apple Metal Performance Shaders (MPS). The software environment was based on Python 3.11.15 and PyTorch 2.11.0, with torchvision 0.26.0 and Ultralytics 8.4.218. Additional libraries used in data processing and augmentation included NumPy 1.26.0, OpenCV 4.10.0.84, Pillow 10.4.0, and Albumentations 2.0.8.

Detection performance was evaluated using precision, recall, mean average precision at an intersection-over-union (IoU) threshold of 0.50 (mAP@0.5), and mean average precision averaged over IoU thresholds from 0.50 to 0.95 in increments of 0.05 (mAP@0.5:0.95). Precision and recall were calculated as Equations (3) and (4):

$$\text{Precision} = \frac{TP}{TP+FP}$$

(3)

and

$$\text{Recall} = \frac{TP}{TP+FN}$$

(4)

where TP, FP, and FN denote true-positive, false-positive, and false-negative detections, respectively.

Average precision (AP) summarizes the precision–recall relationship for an individual defect category. The mean average precision at IoU = 0.50 was calculated across the six PCB defect classes as Equation (5):

$$\text{mAP@0.5} = \frac{1}{C}\sum_{c=1}^{C} A\,P_c^{0.50}$$

(5)

where C = 6 denotes the number of defect categories and ($\text{A}P_c^{0.50}$) represents the average precision of class c at an IoU threshold of 0.50. The more stringent mAP@0.5:0.95 metric averages AP across multiple IoU thresholds and therefore provides a broader assessment of both classification and localization performance.

In addition to aggregate detection metrics, class-wise AP@0.5 values were examined for all six defect categories. This analysis was used to determine whether restricted annotation budgets and semi-supervised learning affected individual PCB defect types differently. All models were evaluated using the same validation and test partitions and the same evaluation procedure, enabling direct comparisons across annotation budgets and training strategies.

## EXPERIMENTAL RESULTS

### Overall Detection Performance

Table 3 compares the detection performance of the supervised and semi-supervised models under different annotation budgets. Increasing the amount of labeled training data consistently improved the supervised YOLOv8n baseline. The SUP-10 model achieved an mAP@0.5 of 0.9299 using only 10% of the training annotations, while increasing the labeled proportion to 20% improved the mAP@0.5 to 0.9621. When all 1,050 training images were labeled, SUP-100 achieved the highest overall performance, with an mAP@0.5 of 0.9894.

**Table 3. Overall detection performance under different annotation budgets.**

| Model | Labeled data | Unlabeled data | Precision | Recall | mAP@0.5 | mAP@0.5:0.95 |
| --- | --- | --- | --- | --- | --- | --- |
| SUP-10 | 10% (105) | – | 0.9151 | 0.8631 | 0.9299 | 0.6874 |
| ST-10 | 10% (105) | 90% (945) | 0.8012 | 0.7062 | 0.7887 | 0.5293 |
| SUP-20 | 20% (210) | – | 0.9552 | 0.9073 | 0.9621 | 0.7395 |
| ST-20 | 20% (210) | 80% (840) | 0.8435 | 0.8008 | 0.8702 | 0.6257 |
| SUP-100 | 100% (1,050) | – | 0.9689 | 0.9657 | 0.9894 | 0.7942 |

Despite the improvement obtained by ST-20 over ST-10, the semi-supervised models did not outperform their supervised counterparts trained with the same labeled subsets. ST-10 remained 0.1412 below SUP-10 in mAP@0.5, whereas ST-20 remained 0.0919 below SUP-20. Nevertheless, the performance gap decreased as the amount of labeled data increased, from approximately 14.12 percentage points in the 10% setting to 9.19 percentage points in the 20% setting. This result indicates that the effectiveness of teacher-generated supervision was strongly dependent on the quality of the initial detector learned from the labeled subset.

The fully supervised models showed a consistent improvement with increasing annotation availability. SUP-10 achieved a precision of 0.9151, recall of 0.8631, mAP@0.5 of 0.9299, and mAP@0.5:0.95 of 0.6874 using only 10% of the labeled training pool. Increasing the labeled proportion to 20% improved these values to 0.9552, 0.9073, 0.9621, and 0.7395, respectively, for SUP-20. When all 1,050 training images were labeled, SUP-100 achieved the highest overall performance, with precision of 0.9689, recall of 0.9657, mAP@0.5 of 0.9894, and mAP@0.5:0.95 of 0.7942.

The Soft Teacher models exhibited the same general positive relationship between annotation availability and detection performance, although their absolute performance remained below the corresponding supervised baselines. ST-10 achieved a precision of 0.8012, recall of 0.7062, mAP@0.5 of 0.7887, and mAP@0.5:0.95 of 0.5293. Increasing the labeled subset from 105 to 210 images improved ST-20 to 0.8435 precision, 0.8008 recall, 0.8702 mAP@0.5, and 0.6257 mAP@0.5:0.95. Thus, doubling the labeled proportion from 10% to 20% produced absolute improvements of 8.15 percentage points in mAP@0.5 and 9.64 percentage points in mAP@0.5:0.95 for the Soft Teacher framework.

## Class-Wise Detection Performance

To investigate whether the effect of limited supervision varied across different PCB defect types, class-wise AP@0.5 values were examined across the supervised and semi-supervised models. Table 4 presents the performance of all five experimental configurations for each of the six defect categories. The results show that increasing the labeled training proportion from 10% to 20% improved AP@0.5 for every defect class in both the supervised and semi-supervised settings, although the magnitude of improvement differed considerably among categories.

**Table 4. Class-wise AP@0.5 performance under different annotation budgets and training strategies.**

| Defect class | SUP-10 | ST-10 | SUP-20 | ST-20 | SUP-100 |
| --- | --- | --- | --- | --- | --- |
| Open | 0.9385 | 0.7801 | 0.9853 | 0.8942 | 0.9947 |
| Short | 0.8507 | 0.5929 | 0.9168 | 0.7121 | 0.9782 |
| Mousebite | 0.9303 | 0.8107 | 0.9556 | 0.8774 | 0.9940 |
| Spur | 0.9403 | 0.7675 | 0.9795 | 0.8786 | 0.9915 |
| Spurious copper | 0.9614 | 0.9244 | 0.9618 | 0.9508 | 0.9877 |
| Pin-hole | 0.9582 | 0.8568 | 0.9737 | 0.9079 | 0.9905 |
| **mAP@0.5** | **0.9299** | **0.7887** | **0.9621** | **0.8702** | **0.9894** |

Among the semi-supervised models, spurious copper exhibited the highest AP@0.5 in both settings, reaching 0.9244 with ST-10 and 0.9508 with ST-20. Pin-hole also showed comparatively strong performance, increasing from 0.8568 to 0.9079. In contrast, short circuit was the most challenging category, with AP@0.5 values of 0.5929 and 0.7121 for ST-10 and ST-20, respectively.

The comparison with the corresponding supervised models shows that the performance gap between supervised and semi-supervised learning was present across all defect categories, but its magnitude varied by class. Under the 10% annotation budget, the largest gap occurred for spur (0.1728 AP points), whereas the smallest gap occurred for spurious copper (0.0370 points). Under the 20% annotation budget, the corresponding gaps were reduced for all classes, with the largest remaining difference observed for short circuit (0.2047 points) and the smallest for spurious copper (0.0110 points).

Increasing the labeled training proportion from 10% to 20% produced the largest semi-supervised gains for short circuit (+0.1191), open (+0.1141), and spur (+0.1111). Mousebite and pin-hole showed more moderate improvements, whereas spurious copper improved by only 0.0265 points because its initial ST-10 performance was already high. These results demonstrate that the effect of annotation availability is strongly class dependent and that aggregate mAP alone does not fully characterize the behavior of semi-supervised PCB defect detection.

Figure 3 visualizes the class-wise AP@0.5 values of ST-10 and ST-20, highlighting both the consistent improvement obtained with additional labeled data and the substantial variation in detection difficulty across defect categories.

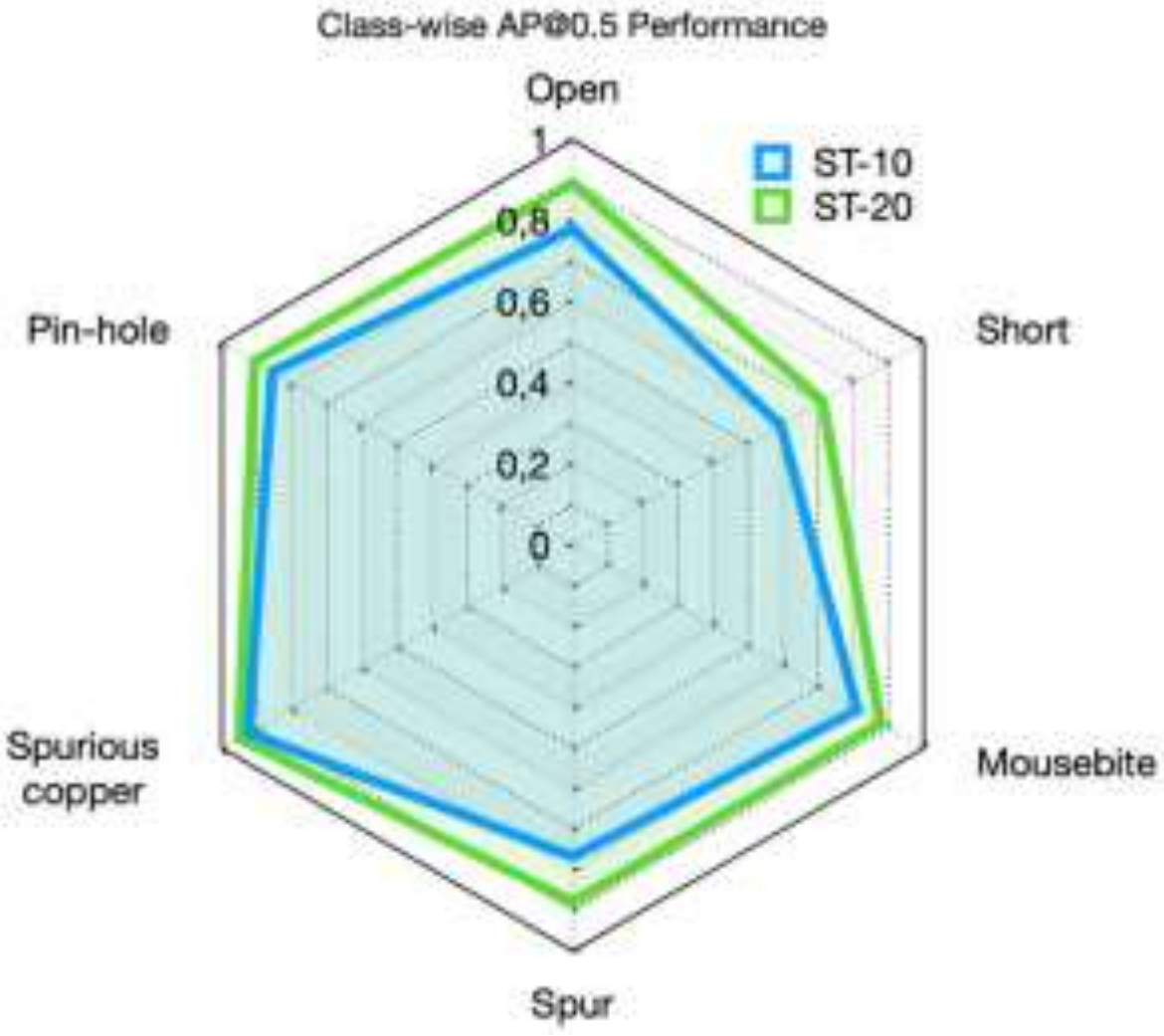

**Figure 3.** Class-wise AP@0.5 comparison of the ST-10 and ST-20 semi-supervised models across the six PCB defect categories. The radar plot illustrates the improvement obtained for each defect category when the labeled training proportion was increased from 10% to 20%.

## DISCUSSION

The results of this study should be interpreted in the context of a rapidly advancing PCB defect detection literature in which fully supervised detectors already achieve very high aggregate accuracy. Recent studies have reported very high aggregate detection performance, including mAP@0.5 values of approximately 98% or higher in several YOLO-based studies. Representative examples include 98.1% reported by Bhattacharya and Cloutier (2022), 98.3% by Xiao et al. (2024), and 98.9% by Chen et al. (2025). Niaz et al. (2025), using a Vision Transformer–Mamba framework, reported a mean average precision of 99.69%, while Li and Shanle (2026) reported an mAP@0.5 of 97.10% using a lightweight RT-DETR-derived architecture. These results might suggest that further research on PCB defect detection should primarily focus on developing increasingly complex detector architectures. However, the practical limitation of such systems is not necessarily the absence of sufficient model capacity, but the requirement for large quantities of accurately localized and categorized training annotations. Recent literature emphasizes that dense annotation of small PCB defects is labor-intensive, while high-yield manufacturing environments naturally provide relatively few defective samples and product-specific board layouts can further limit data transferability (Lee et al., 2025).

This consideration motivated the present study. Rather than attempting to improve the already high fully supervised performance of PCB detectors through another architectural modification, we investigated whether useful detection performance could be obtained when the annotation budget was deliberately restricted. The experimental question was therefore not whether semi-supervised learning could outperform a fully supervised detector trained with the same amount of data, but how effectively unlabeled PCB images could be exploited when only a small fraction of the available training images received human annotations. This distinction is important because the practical objective of a label-efficient inspection system is to reduce the amount of manual annotation required while maintaining sufficiently useful detection performance.

Our results show that the amount of labeled data had a substantial effect on semi-supervised detection performance. Increasing the labeled proportion from 10% to 20% improved ST mAP@0.5 from 0.7887 to 0.8702, corresponding to an absolute gain of 8.14 percentage points. The same increase also improved mAP@0.5:0.95 from 0.5293 to 0.6257. The results indicate that the usefulness of unlabeled data increased when the teacher started from a larger labeled subset. With only 10% of the training images labeled, the teacher had less supervised information available for learning the defect categories, which may have limited the quality of its pseudo-labels. Increasing the labeled proportion to 20% provided a stronger starting point and was accompanied by a clear improvement in semi-supervised detection performance.

At the same time, the semi-supervised models did not reach the performance of their fully supervised counterparts trained using the same labeled subsets. ST-10 achieved 0.7887 mAP@0.5 compared with 0.9299 for SUP-10, while ST-20 achieved 0.8702 compared with 0.9621 for SUP-20. The corresponding gaps decreased from 14.12 percentage points at 10% supervision to 9.19 percentage points at 20% supervision. This result is important because it demonstrates that the availability of unlabeled images does not automatically compensate for missing annotations. Instead, the usefulness of unlabeled data is constrained by the reliability of the pseudo-labels generated from them. In this respect, our findings complement previous PCB semi-supervised studies rather than contradicting them. Previous PCB studies have reported different outcomes from semi-supervised training. Pham et al. (2023), for example, found that consistency-based learning improved robustness in the presence of label noise. Wang et al. (2025) observed an increase in mAP@0.5 when pseudo-labeling was added to their enhanced YOLOv5 framework. Our experiments produced a different pattern, with the semi-supervised models remaining below their supervised counterparts. These results are not directly comparable, however, because the studies differ in their data settings, detector architectures, annotation levels, pseudo-labeling procedures, and evaluation protocols. The differences therefore illustrate how strongly the outcome of semi-supervised PCB detection can depend on the experimental setting.

The class-wise results provide an additional explanation for the observed performance differences. Class-wise results showed a clear difference in how the defect categories responded to limited supervision. ST-10 performed best for spurious copper, with an AP@0.5 of 0.9244, followed by pin-hole (0.8568) and mousebite (0.8107). Short was considerably more difficult, reaching only 0.5929. Moving from 10% to 20% labeled data improved all six classes, although not to the same extent. The largest gains were observed for short (+11.91 percentage points), open (+11.41), and spur (+11.11). Spurious copper improved by only 2.65 points, but its performance was already relatively high with ST-10. These differences show why overall mAP should be interpreted together with class-level results. Similar variation in detection difficulty has also been reported in previous PCB studies, particularly for small or morphologically challenging defects (Chen et al., 2025; Zuo et al., 2026).

Differences among the classes were also evident during the analysis of teacher-generated pseudo-labels. The relationship between prediction confidence and pseudo-label quality varied enough that a single threshold was not suitable for all six categories. We therefore used class-specific thresholds ranging from 0.40 for spur to 0.80 for open, allowing the precision–recall trade-off to be handled separately for each defect type. Threshold selection was based only on the training-side pseudo-label analysis; the held-out test set was not used at any stage of this process. This separation was maintained to prevent test information from influencing pseudo-label filtering. Taken together, these observations indicate that the reliability of teacher predictions can vary substantially by defect type, an issue that becomes especially relevant when only a small portion of the training data is labeled. Because the class-specific thresholds were informed by an exploratory analysis using the ground-truth annotations of the images designated as unlabeled during semi-supervised training, they should be interpreted as empirically calibrated, study-specific settings rather than thresholds obtainable without any labeled information. The ground-truth annotations used for this diagnostic analysis were not provided to the training algorithm and were not used to optimize model parameters; they were used only to characterize teacher prediction quality and determine the confidence thresholds used for pseudo-label filtering.

An additional exploratory experiment investigated whether a generic vision-language model could improve teacher-generated pseudo-labels. CLIP-based verification was evaluated as a possible mechanism for reconsidering the predicted defect class of teacher detections, using the contrastive vision-language representation framework introduced by Radford et al. (2021). However, the experiment did not provide a useful improvement. Under the evaluated configuration, replacing or correcting teacher predictions using CLIP reduced the overall ST-10 test mAP@0.5 from 0.7887 to 0.7772. The observed behavior was also highly class dependent: CLIP performed relatively well for mousebite but poorly for several other defect categories, particularly spurious copper and pin-hole. These findings suggest that generic zero-shot visual-language representations may not provide sufficiently fine-grained domain knowledge for distinguishing visually subtle PCB defect categories.

Consequently, VLM-based verification was not incorporated into the final training pipeline. Rather than indicating that vision-language models are unsuitable for PCB inspection in general, this experiment suggests that domain-specific adaptation or PCB-oriented visual-language representations may be necessary before such models can reliably improve pseudo-label quality.

The present findings can be positioned relative to recent label-efficient PCB inspection strategies. Existing work has explored several complementary directions, including multitask learning, few-shot adaptation of foundation models, semi-automatic annotation, and semi-supervised pseudo-labeling. Previous work has approached limited annotation in PCB inspection from several directions. Tsang et al. (2023) used multitask learning in low-data settings, whereas Lee (2025) examined few-shot adaptation of foundation vision models. The annotation effort itself was the focus of Lee et al. (2025), who developed a semi-automatic labeling framework. More directly related to our setting, Wang et al. (2025) combined an enhanced YOLOv5 detector with semi-supervised pseudo-labeling. Although all of these studies aim to reduce dependence on manually labeled data, they differ considerably in learning strategy, detector architecture, and experimental design. Their reported improvements therefore provide useful context for our results rather than directly comparable performance benchmarks for the YOLOv8-based Soft Teacher implementation evaluated here.

**Table 5.** Comparison of recent label-efficient PCB defect detection approaches and the present study.

| Study | Main approach | Main advantage | Main limitation / remaining issue | Relevance and gain of the present study |
| --- | --- | --- | --- | --- |
| Tsang et al. (2023) | Multitask learning for PCB soldering inspection | Improves learning efficiency under low-data conditions | Does not directly exploit a large unlabeled image pool through teacher–student SSOD | Directly investigates unlabeled-data utilization through pseudo-label-based SSOD |
| Pham et al. (2023) | Consistency-based semi-supervised PCB detection | Demonstrates robustness to label noise and usefulness of unlabeled data | Uses a consistency-based framework rather than advanced teacher–student SSOD; does not explicitly evaluate the 10% and 20% annotation-budget settings used in the present study | Evaluates Soft Teacher-style teacher–student learning under controlled 10% and 20% annotation budgets |
| Xiao et al. (2024) | CDI-YOLO | Very high fully supervised detection performance and fast inference | Relies on supervised annotation; does not address annotation efficiency | Establishes a strong context for why reducing annotation requirements is important |
| Wang et al. (2025) | Enhanced YOLOv5 + single-stage semi-supervised learning | Directly addresses label efficiency and reports improved semi-supervised performance | Focuses primarily on aggregate performance; class-dependent behavior under restricted label ratios remains less characterized | Adds controlled label-budget comparison and systematic class-wise analysis using YOLOv8/Soft Teacher |
| Lee (2025) | Few-shot foundation-model adaptation | Reduces the amount of data needed for adaptation | Few-shot adaptation addresses a different learning paradigm from unlabeled-image exploitation | Provides a complementary label-efficient perspective while our study focuses on unlabeled detection |
| | | | | data |
| Lee et al. (2025) | Semi-automatic labeling using deep embeddings and clustering | Directly reduces human annotation effort | Focuses on annotation assistance rather than end-to-end semi-supervised detector training | Our approach reduces dependence on manual bounding-box annotation by exploiting unlabeled images during training |
| Chen et al. (2025) | Improved YOLOv10 / multiscale edge enhancement | Very high fully supervised accuracy, particularly for small defects | High performance remains dependent on labeled training data | Shows the distinction between architectural accuracy optimization and annotation-efficient learning |
| Li & Shanle (2026) | Lightweight RT-DETR-derived detector | High accuracy with reduced model complexity | Remains primarily fully supervised | Demonstrates that annotation efficiency remains a separate problem from architectural efficiency |
| **Present study** | **YOLOv8n + Soft Teacher + class-aware pseudo-label filtering** | **Explicit 10%/20% label-budget evaluation and class-wise analysis; exploits unlabeled PCB images without additional manual box annotation** | **Does not yet close the performance gap to fully supervised models and remains sensitive to pseudo-label quality** | **Provides an experimental characterization of when semi-supervised PCB detection is useful and which defect classes remain difficult under limited supervision** |

Table 5 places the present results in the context of these label-efficient approaches. The aim of this study was not to introduce another state-of-the-art PCB detector. Recent fully supervised methods already achieve higher aggregate scores on established benchmarks. Instead, we examined annotation efficiency: how much useful detection performance can be obtained when only a small fraction of the training images are manually labeled. The results show that the YOLOv8n-based teacher–student framework was able to use the remaining unlabeled images and reach mAP@0.5 values of 0.7887 and 0.8702 with only 10% and 20% labeled data, respectively. At the same time, the class-wise results exposed differences that are not apparent from the overall mAP values.

The annotation savings are substantial in both semi-supervised settings. ST-10 relied on manual annotations for 105 of the 1,050 training images, while the other 945 images contributed through pseudo-label-based supervision. ST-20 used 210 manually annotated images and incorporated the remaining 840 images in the same way. Neither model matched the corresponding supervised baseline, but both provided a way to extract additional training information from images that would otherwise have remained unused. From an industrial perspective, this trade-off between annotation effort and detection performance is the main practical value of the approach.

Several limitations should be considered when interpreting these results. First, the experiments were performed on a single public PCB benchmark, so the findings do not establish generalization to other manufacturing environments, board layouts, or imaging conditions. Second, performance remained sensitive to the quality of the teacher and its pseudo-labels. Third, the class-specific thresholds were calibrated using ground-truth annotations from images designated as unlabeled during semi-supervised training. Although these annotations were not used for model optimization or test evaluation, the threshold calibration was therefore not fully label-free. The thresholds should consequently be viewed as study-specific empirical settings rather than annotation-independent optimal values. Finally, the CLIP experiment used a generic vision-language model without PCB-specific adaptation. Its negative result should therefore not be taken as evidence against VLM-based PCB inspection in general.

Taken together, the experiments show that semi-supervised learning can make effective use of unlabeled PCB images but does not remove the need for reliable manual annotations. The gain from unlabeled data also depends on how much labeled information is available to initialize the teacher and on the defect, category being learned. This makes annotation budget and class-wise behavior important considerations when evaluating semi-supervised PCB inspection. Rather than competing directly with highly optimized fully supervised detectors on aggregate accuracy, the present approach offers a different perspective: reducing the amount of manual annotation required while retaining useful detection capability.

## CONCLUSION

This study investigated semi-supervised PCB defect detection under restricted annotation budgets using a YOLOv8n-based teacher–student framework adapted from the Soft Teacher paradigm. Rather than pursuing another increase in fully supervised detection accuracy, the study focused on the practical problem of reducing the amount of manually annotated training data while exploiting the large amount of potentially available unlabeled PCB imagery.

The experimental results demonstrated that the proposed framework could achieve meaningful detection performance with substantially reduced annotation requirements. Using 10% and 20% labeled training data, the ST-10 and ST-20 models achieved mAP@0.5 values of 0.7887 and 0.8702, respectively, while exploiting the remaining unlabeled images through pseudo-label-based supervision. Increasing the labeled proportion from 10% to 20% consistently improved performance across all six defect categories, demonstrating the importance of the quality of the labeled initialization for effective semi-supervised learning.

The class-wise results showed that the effect of additional supervision differed across defect categories. Short circuit remained the most difficult class in both labeling settings, while spurious copper and pin-hole were detected more reliably. This variation shows that aggregate mAP does not fully describe how a semi-supervised detector behaves across individual defect types.

The experiments also showed that unlabeled images did not compensate completely for the reduced amount of manual annotation. The performance of the semi-supervised models remained below that of the corresponding fully supervised baselines, indicating that the usefulness of unlabeled data depends on the quality of the teacher predictions and the available labeled initialization. Class-aware confidence filtering provided a practical way to account for differences in pseudo-label reliability. The exploratory CLIP experiment did not improve the detector, suggesting that a generic vision-language model may require PCB-specific adaptation to be useful for fine-grained defect verification.

Overall, the study shows that semi-supervised learning can be useful when annotation resources are limited, but should be viewed as a complement to, rather than a replacement for, reliable manual annotation. The main finding is the trade-off observed between annotation budget and detection performance, together with the substantial differences among defect categories. Future work can extend this analysis to additional PCB datasets and manufacturing conditions, while investigating better pseudo-label calibration and PCB-specific vision-language models. Such approaches may help narrow the remaining gap between semi-supervised and fully supervised detection.

## DECLARATIONS

**Ethics Approval and Consent to Participate.** Not applicable.

**Consent for Publication.** Not applicable.

**Availability of Data and Materials.** The experiments were conducted using the publicly available DeepPCB dataset introduced by Tang et al. (2019). The dataset and corresponding annotations are publicly available from the original dataset repository.

**Competing Interests.** The authors declare that they have no competing interests.

**Funding.** No external funding was received for this study.

**Authors' Contributions.** Both authors contributed equally to this manuscript. Both authors read and approved the final manuscript.